\documentclass[11pt]{article}

\usepackage[a4paper,margin=2.5cm]{geometry}
\usepackage{amsmath,amssymb}
\usepackage{graphicx}
\usepackage{booktabs}
\usepackage{siunitx}
\usepackage{hyperref}
\usepackage[expansion=false]{microtype}

\title{
A Temporally Validated Machine Learning Framework for
Provincial Road Traffic Fatality Prediction in Iran:
Exposure-Aware Forecasting, Spatial Robustness, and Negative Binomial Inference
}

\author{
Abolfazl Moslemi\textsuperscript{1},
Amir Hossein Mozafari\textsuperscript{1},
Shayan Salehi\textsuperscript{1},
Javad B. Ebrahimi\textsuperscript{1}
\\[0.6em]
\textsuperscript{1}Department of Mathematical Sciences,
Sharif University of Technology, Tehran, Iran
\\[0.6em]
{\small
\texttt{abolfazl.moslemi14@sharif.edu}
\quad
\texttt{amir.mozafari04@sharif.edu}
}
\\[0.2em]
{\small
\texttt{shayan.salehi138@sharif.edu}
\quad
\texttt{javad.ebrahimi@sharif.edu}
}
}

\date{}

\begin{document}

\maketitle

\begin{abstract}

Road traffic fatalities remain a major public-health and transportation-safety
challenge, particularly in settings where high-resolution crash outcomes are
not consistently available. This study develops a reproducible predictive and
inferential framework for provincial-level intercity road traffic fatalities in
Iran using heterogeneous traffic, behavioral, speed-related, meteorological,
and fatality data. The final dataset contains 244 province-year observations from
31 provinces across eight years.

To separate exposure magnitude from traffic composition and violation intensity,
raw traffic counts were transformed into vehicle-composition shares and violation
rates, while total traffic volume was explicitly retained as an exposure measure. Predictive performance was evaluated using nested expanding-window temporal
cross-validation. The most recent year was reserved as a locked final holdout. Poisson regression achieved the best development-period temporal
performance, with a mean outer-fold R² of 0.904 and RMSE of 67.79.
On the locked final-year holdout, Lasso regression achieved the strongest
performance with $R^2=0.955$, RMSE=59.94, and MAE=49.70.
Extra Trees also showed competitive performance, while Elastic Net converged
to a solution equivalent to Lasso under the selected regularization setting.
The province-only baseline achieved lower performance with R²=0.834, indicating that persistent
regional heterogeneity accounts for a substantial component of predictable
fatality variation.

A leave-one-province-out robustness analysis showed reduced but still
positive predictive performance under geographic transfer, with performance
varying substantially across models. This analysis highlights that temporal forecasting and spatial transfer
represent different generalization problems. For retrospective statistical
inference, a profiled Negative Binomial model with traffic exposure,
province fixed effects, year fixed effects, and province-clustered
standard errors substantially reduced the overdispersion observed
under the Poisson specification. Some coefficients
retained their direction across sensitivity specifications, but no
policy-relevant predictor provided robust evidence of an independent
association at the conventional 5\% significance level.

These findings demonstrate that strong temporal prediction is achievable,
while also emphasizing the importance of separating predictive performance
from causal or inferential claims and of explicitly testing spatial
generalizability.

\end{abstract}

\section{Introduction}

Road traffic fatalities remain a major public-health and transportation-safety
challenge, particularly in regions where traffic exposure, infrastructure,
enforcement intensity, and emergency-response capacity vary substantially across
space and time. Reliable road-safety planning therefore requires analytical
frameworks that can both forecast future fatality burdens and quantify the
uncertainty associated with observed risk factors.

Machine-learning methods have increasingly been applied to road-safety data
because they can accommodate nonlinear relationships, heterogeneous predictors,
and complex interactions. However, high predictive accuracy does not necessarily
imply reliable statistical interpretation. This distinction is particularly
important in aggregated regional datasets, where persistent geographical
differences may account for a substantial fraction of predictive performance.

Validation design presents an additional challenge. Randomly splitting
province-year observations may produce optimistic estimates of generalization
because observations from the same province can appear in both training and test
sets, while future and historical observations may also be mixed. For applications
concerned with forecasting future fatalities, evaluation should instead preserve
temporal ordering and prevent information from future years from entering model
development.

This study develops a reproducible predictive and inferential framework for
provincial-level intercity road traffic fatalities in Iran. The dataset integrates
fatality counts with traffic exposure, vehicle composition, behavioral violation
rates, annualized average streaming speed, and meteorological variables across
31 provinces over eight years. Prediction and statistical inference are deliberately treated as
separate analytical objectives.

Predictive models are evaluated using nested expanding-window temporal
cross-validation, while the most recent year is reserved as a locked final
holdout. Spatial transferability is assessed separately through
leave-one-province-out validation. For retrospective statistical inference,
fatality counts are analyzed using an exposure-adjusted Negative Binomial model
with province and year fixed effects and province-clustered standard errors.

The main contributions of this study are:

\begin{enumerate}

    \item A temporally ordered validation architecture that avoids random
    province-year splitting and provides a realistic estimate of future-year
    predictive performance.

    \item Exposure-aware feature construction based on vehicle-composition shares
    and violation rates rather than relying exclusively on raw traffic counts.

    \item A clear separation between machine-learning prediction and statistical
    inference for overdispersed count outcomes.

    \item Explicit evaluation of spatial transferability and inferential robustness
    using leave-one-province-out validation, province jackknife analysis, and
    estimator-sensitivity tests.

\end{enumerate}

Together, these components distinguish temporal forecasting performance,
spatial generalizability, and statistical association rather than treating them
as interchangeable measures of model quality.

\section{Related Literature}

\subsection{Statistical Modeling of Crash Counts}

Crash-frequency analysis has traditionally relied on count-data models because
crash and fatality outcomes are non-negative integer observations. Poisson
regression provides a natural starting point, but its equidispersion assumption
is frequently inconsistent with transportation-safety data. Negative Binomial
models have therefore become a widely used alternative when unobserved
heterogeneity produces variance greater than the conditional mean
\cite{lord2010crash}.

These considerations are particularly relevant for aggregated regional
fatality data. Differences in traffic exposure, infrastructure, enforcement,
vehicle composition, and other unobserved characteristics may generate
substantial heterogeneity across geographical units. Statistical analyses must
therefore distinguish variation associated with exposure from variation in the
conditional fatality rate.

\subsection{Machine Learning in Road-Safety Analysis}

The increasing availability of heterogeneous transportation data has led to
growing use of machine-learning methods in road-safety research. Systematic
reviews document applications of neural networks, tree-based ensembles,
support-vector methods, and other flexible algorithms to crash occurrence,
frequency, and severity prediction \cite{silva2020ml,ali2024review}. These
methods can capture nonlinearities and interactions that may be difficult to
specify using conventional regression models.

Higher predictive flexibility, however, creates an important interpretive
challenge. Predictive accuracy and identification of causal mechanisms are
distinct objectives, and models optimized for forecasting should not
automatically be interpreted as providing causal estimates
\cite{mannering2020prediction}. Recent work on interpretable machine learning
in crash-frequency analysis similarly emphasizes that variable importance or
model interpretation should not be conflated with causal effects
\cite{wen2022interpretability}.

\subsection{Validation, Temporal Structure, and Generalizability}

Model evaluation is another important methodological issue. In time-dependent
data, the validity of conventional cross-validation depends on the underlying
dependence and error structure, and its application is not straightforward
\cite{bergmeir2018cv}. For a study whose explicit objective is future-year
forecasting, evaluation procedures that preserve temporal ordering provide a
direct alignment between the validation design and the intended prediction
task. This consideration is particularly important when repeated observations
are available for the same geographical units.

Recent reviews of machine-learning crash prediction have identified limitations
in future forecasting and continuing challenges in model development,
evaluation, and application \cite{ali2024review}. Accordingly, temporal
prediction within previously observed regions and spatial transfer to
previously unseen regions are treated here as separate forms of
generalization.

\subsection{Road Traffic Fatalities in Iran}

Road traffic injury remains an important public-health burden in Iran. The
World Health Organization estimated 18,156 road traffic deaths in Iran in
2021 (95\% CI: 15,856--20,456), corresponding to an estimated rate of 20.6
deaths per 100,000 population \cite{who2024iranprofile}. National and
subnational analyses have also demonstrated substantial geographical variation
in road-traffic injury burden across Iran's provinces \cite{tafti2023iran}.

Previous Iranian studies have investigated fatality risk using detailed crash
registries and conventional statistical models. For example, analysis of
traffic records from six populous provinces identified associations involving
driver behavior, road characteristics, environmental conditions, and vehicle
factors \cite{jahanjoo2022iran}. Such studies provide important crash-level
evidence, but differ from the present study's province-year forecasting
objective.

The present work extends this literature by jointly addressing three questions
that are often combined: how accurately provincial fatalities can be predicted
in future years, whether predictive models transfer to provinces absent from
training, and whether specific traffic indicators show robust adjusted
associations with fatality counts. These questions are evaluated using
separate predictive and inferential procedures.

\section{Data and Methods}

\subsection{Study Design and Data Structure}

The study uses an annual province-level panel dataset describing intercity road
traffic conditions and fatalities in Iran. The analytical unit is a
province-year observation. After data cleaning, the final dataset contains 244
observations covering 31 provinces during the Iranian calendar years
1395--1402.

After one-year lag construction for forecasting and removal of observations
without previous-year information, the final forecasting dataset contained
213 province-year observations.

The dependent variable is the annual number of intercity road traffic
fatalities (\texttt{death}). Based on the accompanying project documentation,
the merged analytical dataset was assembled from three data streams:
traffic volume, vehicle classification, traffic violations, and speed
measurements from Iran's 141 road-monitoring system; temperature and rainfall
data from the World Bank Climate Change Knowledge Portal; and intercity
fatality counts from the Legal Medicine Organization of Iran.

The original traffic variables include annual recorded traffic volume
(\texttt{num\_all}) and five vehicle-category volume counts
(\texttt{num\_c1}--\texttt{num\_c5}). Behavioral indicators include recorded
speeding violations (\texttt{TV\_S}), tailgating or insufficient-following-distance
violations (\texttt{TV\_D}), and improper-overtaking violations
(\texttt{TV\_O}). The variable \texttt{A\_S} represents the annualized average
streaming speed, measured in km/h. Meteorological variables include annual
temperature, measured in degrees Celsius, and rainfall, measured in millimeters.

The computational workflow provided with this study enables reproduction
of the data-processing, feature-engineering, modeling, and inference steps
from the supplied province-year input dataset. The source-level acquisition and
original merging procedures for the underlying traffic, meteorological, and
fatality records are not included in the present repository. Reproducibility
claims therefore refer to data cleaning, feature engineering, modeling,
statistical inference, and manuscript generation from the supplied merged input
onward.

\subsection{Data Cleaning and Quality Control}

Data preparation was implemented deterministically before model development.
Year 1403 was excluded because it was outside the complete analysis window.
Four province-year records identified during source-data validation were also
excluded: West Azerbaijan (1402), Zanjan (1402), Yazd (1402), and Tehran
(1400).

The cleaned dataset was audited for missing values, duplicated province-year
records, invalid numeric values, negative count variables, and inconsistencies
between total traffic volume and the sum of the five vehicle-category counts.
No critical data-quality violations remained after preprocessing.

Potential statistical outliers were identified using interquartile-range
diagnostics but were not automatically removed. This choice was made because
extreme province-year observations may reflect genuine regional heterogeneity
rather than data errors.

\subsection{Exposure-Aware Feature Engineering}

Raw traffic counts can primarily reflect differences in traffic exposure rather
than differences in road-safety risk. We therefore transformed several raw
variables into exposure-aware predictors.

For vehicle category $k$, the traffic-composition share was defined as

\begin{equation}
s_{k,it}
=
\frac{N_{k,it}}{N_{it}},
\end{equation}

where $N_{k,it}$ is the traffic volume of vehicle category $k$ in province $i$
during year $t$, and $N_{it}$ is total traffic volume.

Because the five shares sum to one, Class 1 was treated as the reference
category and only the shares of Classes 2--5 were included simultaneously in
the predictive models.

Traffic-violation counts were converted into exposure-normalized rates:

\begin{equation}
R_{it}
=
\frac{V_{it}}{N_{it}}
\times 100{,}000,
\end{equation}

where $V_{it}$ denotes the relevant violation count. Separate rates were
constructed for speeding, tailgating, and unsafe overtaking.

For predictive modeling, total traffic exposure was retained through the
transformation

\begin{equation}
X_{it}^{(\mathrm{exposure})}
=
\log(N_{it}).
\end{equation}

For one-year-ahead forecasting, predictors were shifted by one year to
ensure that only information available at time $t-1$ was used to predict
fatalities at time t. The forecasting feature set included lagged traffic
exposure, vehicle composition shares, violation rates, meteorological
variables, and previous-year fatalities. Province was included as a categorical predictor
where appropriate.

\subsection{Predictive Modeling Framework}

The predictive objective was to forecast annual fatality counts for future
years in provinces represented in the historical training data. A diverse set
of linear, regularized, nonlinear, and ensemble models was evaluated.

The candidate models included ordinary linear regression, Ridge regression,
Lasso, Elastic Net, Poisson regression, Random Forest, Extra Trees, Gradient
Boosting, $k$-nearest neighbors, and support-vector regression. Two additional
benchmarks were included: a mean-prediction baseline and a province-only Ridge
model designed to quantify the predictive contribution of persistent regional
heterogeneity.

Continuous predictors were standardized within model pipelines for
scale-sensitive algorithms. Province indicators were one-hot encoded with one
reference category omitted. All preprocessing operations were fitted only on
the corresponding training data to avoid information leakage.

Hyperparameters were selected within the training data using grid search.
Regularization strengths were searched over logarithmic grids, while ensemble,
nearest-neighbor, and support-vector models used predefined parameter grids.
The same temporally ordered validation architecture was used for model
comparison.

\subsection{Temporal Validation Strategy}

Random train-test splitting was deliberately avoided because the observations
form a repeated province-year panel. Random splitting could place observations
from the same province in both training and test sets and could mix earlier and
later years, producing an optimistic estimate of forecasting performance.

Instead, model development used expanding-window temporal validation. The
latest year, 1402, was locked before model comparison and was not used for
model selection.

The development sample therefore consisted of 185 province-year
observations from years 1396--1401, while year 1402 formed the final
holdout with 28 observations.

Nested temporal model comparison used three outer forecasting folds:

\begin{align}
1396\text{--}1398 &\rightarrow 1399,\\
1396\text{--}1399 &\rightarrow 1400,\\
1396\text{--}1400 &\rightarrow 1401.
\end{align}

Within each outer training period, hyperparameters were selected using
additional expanding-window inner validation. Model ranking was based primarily
on mean outer-fold root mean squared error (RMSE), while $R^2$ and mean absolute
error (MAE) were reported as complementary measures.

After the predictive model and comparison set had been frozen, each selected
model was tuned using development-period temporal validation, refitted on the
complete 1396--1401 development sample, and evaluated once on the locked 1402
holdout.

\subsection{Spatial Transferability Analysis}

Temporal forecasting and spatial transfer were treated as distinct
generalization problems. To examine whether models trained on existing
provinces could generalize to a province completely absent from training,
leave-one-province-out validation was performed on the development-period data.

For each iteration, all observations belonging to one province were withheld,
the model was trained on the remaining provinces, and predictions were produced
for the excluded province. Province identity was not included as a predictor in
this experiment because the held-out province had no representation in the
training data.

This analysis was interpreted as a spatial-transfer stress test rather than as
a replacement for the primary temporal validation design.

\subsection{Retrospective Statistical Inference}

Predictive modeling and statistical inference were conducted separately.
The inferential analysis used the complete cleaned panel because its objective
was retrospective estimation of adjusted associations rather than prospective
evaluation of predictive performance.

Fatality counts were modeled using a log-linked count model with traffic
exposure incorporated as an offset:

\begin{equation}
\log(\mu_{it})
=
\log(N_{it})
+
\mathbf{x}_{it}^{\top}\boldsymbol{\beta}
+
\alpha_i
+
\gamma_t,
\end{equation}

where $\mu_{it}$ is the expected fatality count, $N_{it}$ is total traffic
exposure, $\mathbf{x}_{it}$ contains the observed traffic, behavioral, and
meteorological covariates, $\alpha_i$ represents province fixed effects, and
$\gamma_t$ represents year fixed effects.

An initial Poisson specification exhibited substantial overdispersion, with a
Pearson dispersion statistic of approximately 8.06. Therefore, the primary
inferential specification used a Negative Binomial variance function,

\begin{equation}
\mathrm{Var}(Y_{it}\mid X)
=
\mu_{it}
+
\theta \mu_{it}^{2}.
\end{equation}

The Negative Binomial dispersion parameter, denoted as \texttt{alpha} in the
implementation, was selected through an AIC-based profile search and then held
fixed for the final clustered specification. The selected value was approximately $0.0146$, yielding a
Pearson dispersion statistic of approximately 1.15.

Standard errors were clustered by province to account for within-province
dependence. Vehicle-composition coefficients were rescaled to represent a
10-percentage-point change, while violation-rate coefficients were rescaled to
represent an increase of 1,000 violations per 100,000 traffic units. Results are
reported as regression coefficients, incidence-rate ratios (IRRs), 95\%
confidence intervals, and two-sided $p$-values.

\subsection{Inferential Robustness Checks}

Three complementary diagnostics were used to evaluate inferential stability.

First, variance inflation factors and pairwise correlations were examined to
assess multicollinearity among the policy-relevant covariates. The maximum VIF
was approximately 3.1, indicating no severe multicollinearity.

Second, a leave-one-province-out coefficient jackknife was performed by
refitting the Negative Binomial specification after excluding each province in
turn. This analysis assessed whether coefficient signs or significance patterns
were driven by individual provinces.

Third, estimator sensitivity was assessed across Poisson fixed-effects,
Negative Binomial fixed-effects, Poisson generalized estimating equations
(GEE), and Negative Binomial GEE specifications. These models were used as
robustness checks rather than as alternative procedures for selecting
statistically significant findings.

All model-selection rules and inferential specifications were fixed before
interpretation of the final results.

\section{Results}

\subsection{Temporal Model Comparison}

The nested expanding-window evaluation revealed substantial differences across
predictive approaches. Poisson regression achieved the strongest development-period temporal
performance according to the predefined RMSE-based ranking criterion.
It obtained a mean outer-fold $R^2$ of 0.904, RMSE of 67.79,
and MAE of 52.97. The province-only Ridge benchmark also performed strongly, reaching a
mean $R^2$ of 0.881 and RMSE of 74.94.

The relatively strong province-only performance indicates that persistent
regional heterogeneity accounts for a substantial share of between-province
variation in annual fatality counts. Nevertheless, Poisson regression reduced mean temporal RMSE by approximately
9.5\% relative to the province-only baseline.

\begin{table}
\caption{Nested temporal cross-validation performance of candidate models.}
\label{tab:predictive_benchmark}
\resizebox{\textwidth}{!}{%
\begin{tabular}{rlrrrrr}
\toprule
Rank & Model & Mean R2 & SD R2 & Mean RMSE & SD RMSE & Mean MAE \\
\midrule
1 & Poisson Regression & 0.904 & 0.031 & 67.791 & 17.467 & 52.968 \\
2 & Previous-year fatalities & 0.893 & 0.025 & 71.572 & 14.059 & 56.309 \\
3 & Province-only Ridge & 0.881 & 0.070 & 74.942 & 32.275 & 56.639 \\
4 & Extra Trees & 0.879 & 0.048 & 76.313 & 25.004 & 58.017 \\
5 & Linear Regression & 0.875 & 0.045 & 77.338 & 22.826 & 59.414 \\
6 & K-Nearest Neighbors & 0.870 & 0.067 & 77.588 & 28.866 & 59.838 \\
7 & Random Forest & 0.873 & 0.034 & 77.757 & 16.822 & 60.304 \\
8 & Gradient Boosting & 0.873 & 0.021 & 77.893 & 12.520 & 59.780 \\
9 & Ridge Regression & 0.873 & 0.024 & 78.656 & 17.720 & 60.290 \\
10 & ElasticNet Regression & 0.871 & 0.023 & 79.394 & 17.990 & 60.989 \\
11 & Lasso Regression & 0.864 & 0.017 & 81.491 & 17.554 & 62.485 \\
12 & Support Vector Regression & 0.802 & 0.067 & 98.668 & 31.198 & 68.259 \\
13 & Mean Baseline & -0.049 & 0.055 & 225.864 & 40.344 & 170.910 \\
\bottomrule
\end{tabular}
}
\end{table}

\begin{figure}[htbp]
    \centering
    \includegraphics[width=0.90\textwidth]
    {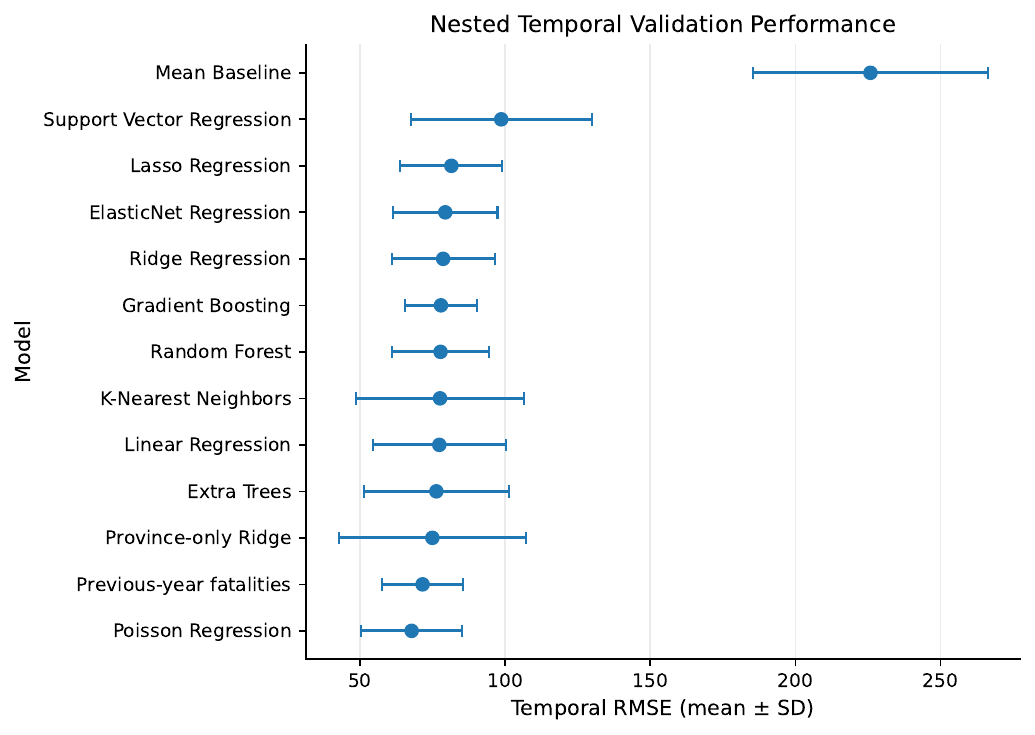}
    \caption{
    Nested expanding-window temporal validation performance.
    Points represent mean RMSE across outer forecasting folds and error bars
    represent one standard deviation.
    }
    \label{fig:model_benchmark}
\end{figure}

Figure~\ref{fig:model_benchmark} summarizes the temporal benchmarking results.

\subsection{Locked Final-Year Evaluation}

After model selection had been completed using only years 1396--1401, the
frozen models were refitted on the full development period and evaluated once
on the locked 1402 holdout.

Lasso regression achieved the strongest predictive performance on the locked
final-year holdout, reaching $R^2=0.955$, RMSE = 59.94, and MAE = 49.70.
Elastic Net achieved similar performance with
$R^2=0.954$, RMSE=60.45, and MAE=49.75, while Extra Trees also performed
strongly with $R^2=0.946$, RMSE=65.18, and MAE=51.44.

The selected Elastic Net specification used an $l_1$ ratio of 1.0 and therefore
reduced to a purely $l_1$-penalized solution. Its similarity to the Lasso result
should consequently not be interpreted as independent corroboration from a
distinct regularization structure.

\begin{table}
\caption{Performance on the locked final-year temporal holdout.}
\label{tab:final_holdout}
\resizebox{\textwidth}{!}{%
\begin{tabular}{rlrrrr}
\toprule
Rank & Model & Development CV RMSE & Final R2 & Final RMSE & Final MAE \\
\midrule
1 & Lasso Regression & 69.538 & 0.955 & 59.942 & 49.700 \\
2 & ElasticNet Regression & 69.595 & 0.954 & 60.448 & 49.748 \\
3 & Extra Trees & 74.158 & 0.946 & 65.178 & 51.440 \\
4 & Poisson Regression & 67.639 & 0.927 & 75.810 & 43.190 \\
5 & Province-only Ridge & 74.810 & 0.834 & 114.598 & 81.620 \\
\bottomrule
\end{tabular}
}
\end{table}

\begin{figure}[htbp]
    \centering
    \includegraphics[width=0.72\textwidth]
    {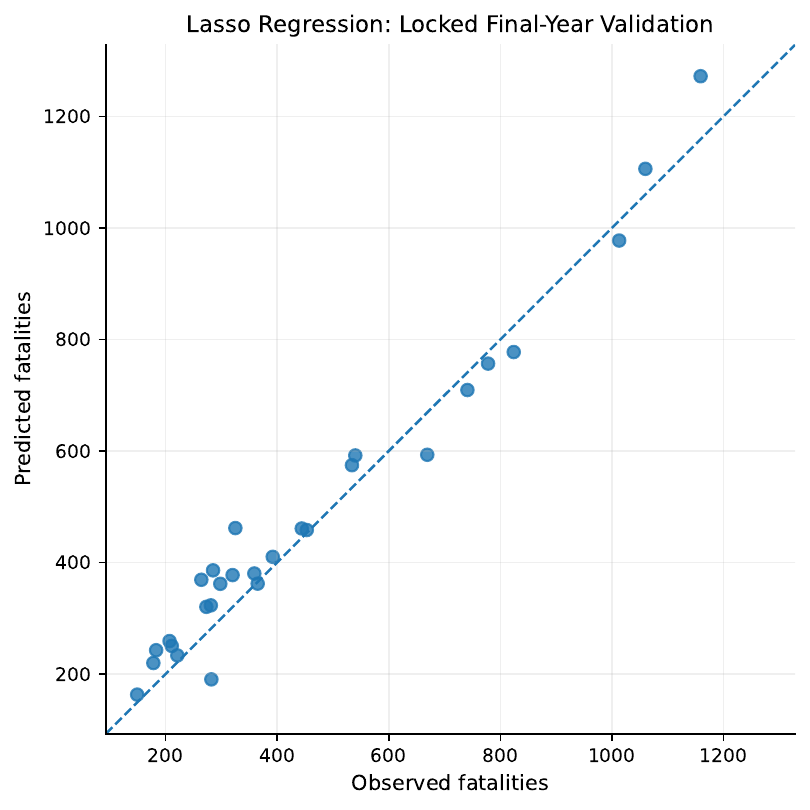}
    \caption{
    Observed versus Lasso-predicted fatalities in the locked 1402
    holdout. The dashed diagonal represents perfect prediction.
    }
    \label{fig:actual_predicted}
\end{figure}

Observed and Lasso-predicted fatality counts are shown in
Figure~\ref{fig:actual_predicted}. Most observations lie relatively close to
the identity line, although prediction errors remain heterogeneous across
provinces.

\begin{figure}[htbp]
    \centering
    \includegraphics[width=0.88\textwidth]
    {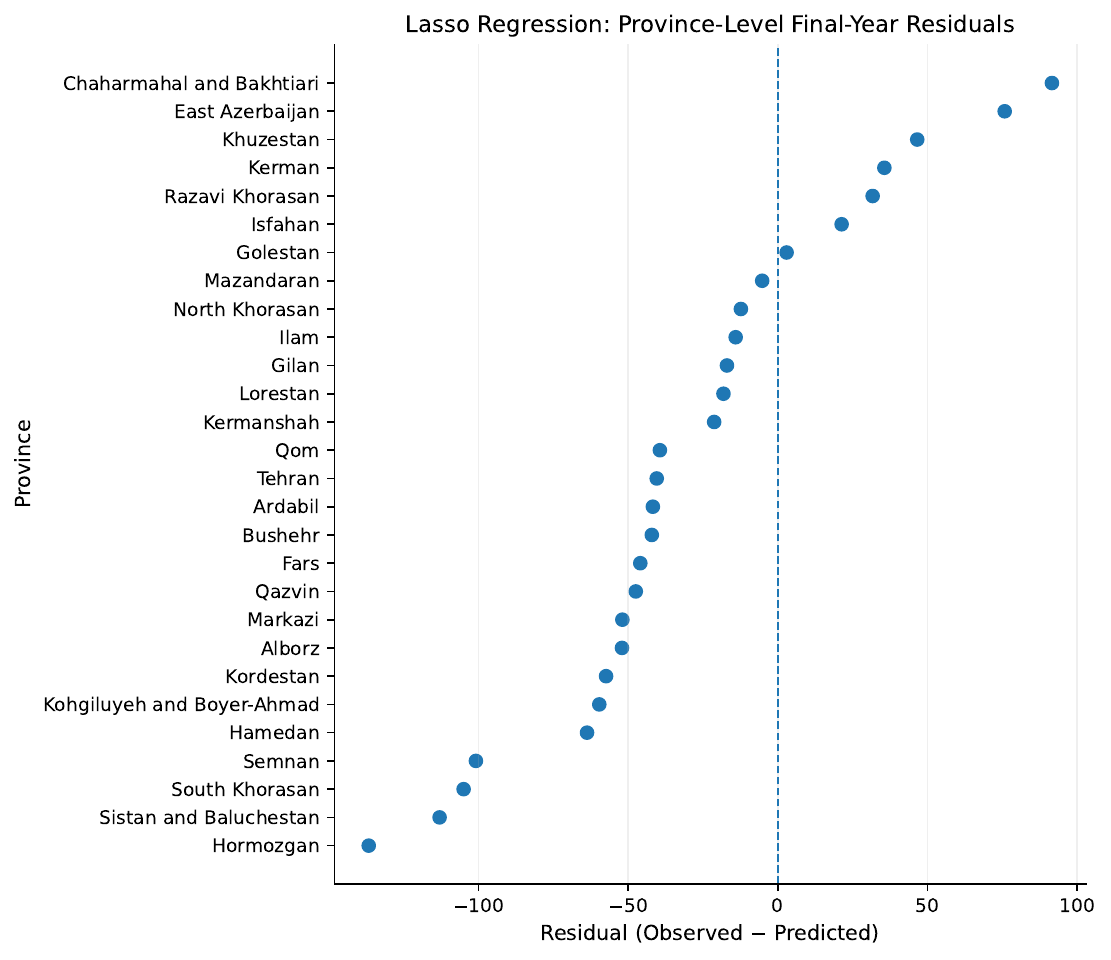}
    \caption{
    Province-level Lasso residuals in the locked final-year holdout.
    }
    \label{fig:final_residuals}
\end{figure}

Province-level residuals are displayed in
Figure~\ref{fig:final_residuals}.

\subsection{Spatial Transferability}

The spatial-transfer stress test produced heterogeneous performance across
models. Linear regularized models achieved the strongest transfer performance,
with Lasso regression obtaining the lowest global RMSE (55.81), followed closely
by Ridge regression (RMSE=56.34). Extra Trees also maintained competitive
performance with an RMSE of 73.62, whereas Poisson regression showed weaker
transfer performance with an RMSE of 126.10.

These results indicate that spatial generalization differs from temporal
forecasting performance. Although several models retained predictive ability
when provinces were excluded from training, model behavior varied substantially
across algorithms.

\begin{tabular}{lrrr}
\toprule
Model & LOPO R2 & LOPO RMSE & LOPO MAE \\
\midrule
Lasso Regression & 0.934 & 55.805 & 41.416 \\
Ridge Regression & 0.932 & 56.344 & 42.488 \\
Extra Trees & 0.885 & 73.618 & 49.780 \\
ElasticNet Regression & 0.769 & 104.204 & 78.419 \\
Poisson Regression & 0.661 & 126.104 & 74.473 \\
\bottomrule
\end{tabular}

These results indicate that temporal forecasting and spatial transfer represent
different generalization settings. Therefore, model performance should be
interpreted according to the intended deployment scenario.

\begin{figure}[htbp]
    \centering
    \includegraphics[width=0.78\textwidth]
    {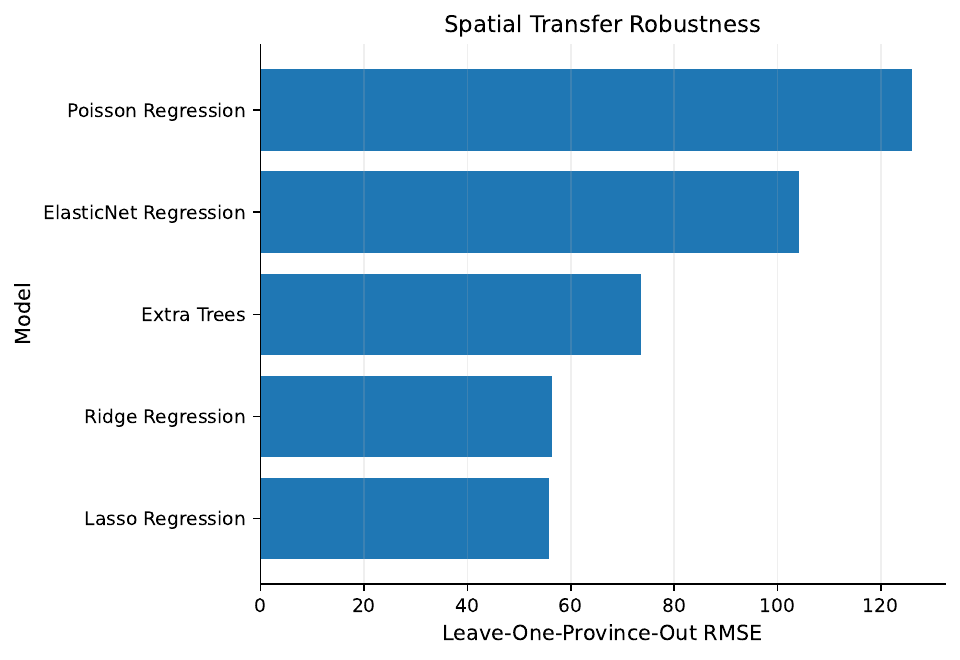}
    \caption{
    Leave-one-province-out spatial transfer performance. Lower RMSE indicates
    better predictive performance.
    }
    \label{fig:spatial_transfer}
\end{figure}

\subsection{Negative Binomial Inference}

The initial Poisson fixed-effects model showed substantial overdispersion, with
a Pearson dispersion statistic of approximately 8.06. The profiled Negative
Binomial specification substantially improved this diagnostic. The selected
dispersion parameter was approximately 0.0146, and the corresponding Pearson
dispersion statistic was approximately 1.15.

\begin{table}
\caption{Primary profiled Negative Binomial association estimates.}
\label{tab:primary_inference}
\resizebox{\textwidth}{!}{%
\begin{tabular}{lrrrrrr}
\toprule
Variable & Coefficient & Clustered SE & p-value & IRR & IRR CI Lower & IRR CI Upper \\
\midrule
Class 2 share (+10 pp) & -0.010 & 0.184 & 0.957 & 0.990 & 0.690 & 1.421 \\
Class 3 share (+10 pp) & -0.125 & 0.276 & 0.650 & 0.882 & 0.514 & 1.515 \\
Class 4 share (+10 pp) & 0.466 & 0.448 & 0.299 & 1.593 & 0.662 & 3.836 \\
Class 5 share (+10 pp) & -0.249 & 0.420 & 0.554 & 0.780 & 0.342 & 1.776 \\
Speeding rate (+1000) & 0.003 & 0.006 & 0.615 & 1.003 & 0.992 & 1.014 \\
Tailgating rate (+1000) & 0.001 & 0.005 & 0.818 & 1.001 & 0.991 & 1.012 \\
Overtaking rate (+1000) & 0.026 & 0.027 & 0.336 & 1.027 & 0.973 & 1.083 \\
Average streaming speed & 0.007 & 0.006 & 0.214 & 1.007 & 0.996 & 1.018 \\
Temperature & 0.044 & 0.024 & 0.066 & 1.045 & 0.997 & 1.095 \\
Rainfall & 0.000 & 0.000 & 0.668 & 1.000 & 0.999 & 1.001 \\
\bottomrule
\end{tabular}
}
\end{table}

None of the policy-relevant covariates provided robust evidence of an adjusted
association with fatality counts at the conventional 5\% significance level.

For speeding, the estimated coefficient was positive
($\beta=0.00279$ per 1,000-unit increase in the normalized violation rate), but
the association was imprecisely estimated
($p=0.615$). The corresponding incidence-rate ratio was approximately 1.003,
with a 95\% confidence interval spanning one.

The Class 2 vehicle-share coefficient was slightly negative
($\beta=-0.0099$ per 10-percentage-point increase), but the estimate was also
highly uncertain ($p=0.957$). Consequently, the analysis does not support a
protective ``pacing effect'' associated with Class 2 vehicle composition.

Temperature showed the smallest primary-model $p$-value among the examined
covariates ($p\approx0.066$), but it did not cross the conventional
significance threshold and was not consistently significant across robustness
specifications.

\begin{figure}[htbp]
    \centering
    \includegraphics[width=0.82\textwidth]
    {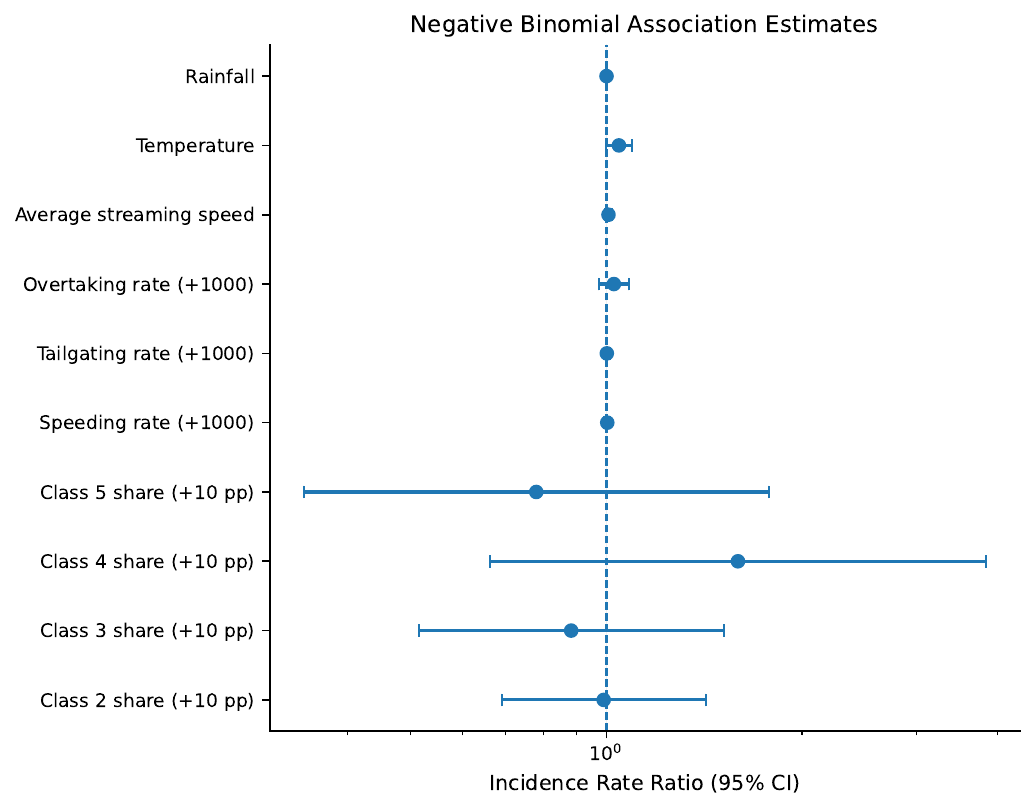}
    \caption{
    Incidence-rate ratios and 95\% confidence intervals from the primary
    exposure-adjusted Negative Binomial model. The vertical reference line at
    IRR = 1 represents no adjusted association.
    }
    \label{fig:inference_forest}
\end{figure}

Figure~\ref{fig:inference_forest} displays the incidence-rate ratios and
95\% confidence intervals from the primary Negative Binomial specification.

\subsection{Inferential Robustness}

Multicollinearity diagnostics did not indicate severe instability among the
policy-relevant predictors. The maximum variance inflation factor was
approximately 3.1, and no pairwise correlation exceeded an absolute value of
0.70.

The leave-one-province-out coefficient jackknife showed that the speeding
coefficient remained positive in approximately 97\% of province omissions, but
it was never statistically significant. The Class 2 vehicle-share coefficient
was more sensitive to province exclusion and did not display comparable sign
stability.

Estimator-sensitivity analysis produced the same general conclusion. Speeding
remained positive across the Poisson, Negative Binomial, and GEE
specifications, but none produced a statistically significant association.
No policy-level predictor was consistently significant across the complete
robustness set.

\begin{table}
\caption{Robustness of inferential results across province jackknife and alternative estimators.}
\label{tab:inference_robustness}
\resizebox{\textwidth}{!}{%
\begin{tabular}{llrrrr}
\toprule
Variable & Jackknife Sign Stability & Jackknife Significant Fraction & Sensitivity Same-Sign Fraction & Significant Sensitivity Models & Minimum Sensitivity p-value \\
\midrule
Average streaming speed & high & 0.000 & 1.000 & 0 & 0.054 \\
Overtaking rate & high & 0.032 & 1.000 & 0 & 0.283 \\
Rainfall & high & 0.000 & 1.000 & 0 & 0.621 \\
Class 2 share & unstable & 0.000 & 1.000 & 0 & 0.953 \\
Class 3 share & high & 0.000 & 1.000 & 0 & 0.155 \\
Class 4 share & high & 0.000 & 1.000 & 0 & 0.089 \\
Class 5 share & high & 0.000 & 0.500 & 0 & 0.468 \\
Speeding rate & high & 0.000 & 1.000 & 0 & 0.359 \\
Tailgating rate & high & 0.000 & 1.000 & 0 & 0.786 \\
Temperature & high & 0.129 & 1.000 & 1 & 0.039 \\
\bottomrule
\end{tabular}
}
\end{table}

Taken together, the inferential analyses suggest that coefficient direction
alone should not be interpreted as evidence of an independent or causal effect.
The data provide substantially stronger support for the predictive conclusions
than for specific policy-level associations.

\section{Discussion}

This study evaluated provincial road traffic fatality prediction in Iran using
a framework that explicitly separates temporal forecasting, spatial transfer,
and statistical inference. The results show that these three questions lead to
substantially different conclusions and should not be treated as interchangeable
measures of model performance.

\subsection{Strong Temporal Prediction but Important Regional Structure}

Poisson regression achieved the best average temporal performance under the
nested validation design, while Lasso regression achieved the strongest final
holdout performance with a final-year $R^2$ of 0.955. This difference between development-period ranking and final holdout performance reflects the uncertainty inherent in forecasting evaluation with a limited number of yearly observations. This indicates that a
large proportion of between-province variation in annual fatalities could be
predicted when historical observations from those provinces were available.

However, the province-only Ridge benchmark also performed strongly, achieving
a mean temporal $R^2$ of 0.881 during model development and a final-year
$R^2$ of 0.834. This result is important because it indicates that persistent
regional differences account for a substantial component of predictive
performance.

The improvement of the predictive models over the province-only benchmark
indicates that traffic, behavioral, and environmental variables provide
additional predictive information beyond persistent provincial differences.
However, the magnitude of this improvement should be interpreted considering
the strong contribution of geographical heterogeneity.

Such heterogeneity may reflect persistent differences in traffic demand, road
network characteristics, enforcement, emergency response, infrastructure,
vehicle fleets, socioeconomic conditions, and other unobserved provincial
characteristics. Flexible ensemble methods may capture interactions between
these observed predictors more effectively than linear models, but the present
analysis does not identify the causal origin of the regional differences.

\subsection{Temporal Forecasting and Spatial Transfer Represent Different
Generalization Problems}

One of the most consequential findings is the contrast between temporal and
spatial validation. While several models maintained positive performance under leave-one-province-out
validation, the magnitude of transferability varied considerably across
algorithms.

This variation indicates that model generalization depends on the type of
algorithm and the extent to which learned relationships remain stable across
geographical units.
Consequently, the predictive framework should not be interpreted as a model
that can be transferred without recalibration to previously unseen provinces.

This distinction is consistent with broader concerns regarding generalizability
in machine-learning-based road-safety modeling \cite{ali2024review}. A model may
perform well under temporal validation while failing under geographical domain
shift. Reporting only random or temporally mixed validation could obscure this
limitation.

From an operational perspective, the present model is therefore best viewed as
a forecasting system for provinces with historical observations rather than as
a universally transferable spatial prediction model.

\subsection{Prediction and Statistical Association Lead to Different Conclusions}

The inferential results further illustrate why predictive performance should
not be equated with evidence about specific risk factors. The initial Poisson
model exhibited substantial overdispersion, supporting the use of a Negative
Binomial specification for retrospective association analysis. This is
consistent with the established use of overdispersed count models in crash and
fatality research \cite{lord2010crash}.

After adjustment for traffic exposure, province fixed effects, year fixed
effects, and within-province dependence, none of the examined policy-relevant
covariates showed a robust independent association with fatality counts at the
conventional 5\% significance level.

The speeding coefficient remained positive in the primary Negative Binomial
model and across sensitivity specifications, but its confidence interval
included the null value and the association was not statistically significant.
The data therefore do not support a claim that the present aggregate analysis
has independently established speeding as a dominant driver of provincial
fatality differences.

Similarly, the negative coefficient associated with the Class 2 vehicle share
was small, statistically uncertain, and sensitive to province omission. The
results consequently provide no robust support for interpreting this pattern as
a protective ``pacing effect.''

These findings do not imply that speeding, vehicle composition, or average
streaming speed are unimportant for road safety. Rather, they indicate that the present
province-year panel does not provide sufficient adjusted evidence to estimate
their independent effects reliably. Crash-level causal relationships and
province-level predictive associations represent different analytical
questions.

This distinction between forecasting and causal interpretation has been
emphasized in highway-safety research \cite{mannering2020prediction} and is
particularly important when flexible machine-learning models are applied to
aggregated observational data.

\subsection{Implications for Road-Safety Modeling}

The results suggest several practical implications. First, validation design can
substantially affect conclusions about model usefulness. Temporally ordered
evaluation provides a more realistic approximation of future forecasting than
randomly splitting repeated province-year observations.

Second, simple geographical baselines should be included in regional prediction
studies. Without the province-only benchmark, the high $R^2$ of the machine
learning models could incorrectly be attributed entirely to detailed behavioral,
meteorological, and traffic predictors.

Third, spatial-transfer validation should be reported separately when models are
intended for deployment in geographical units absent from training. The present
results show that temporal accuracy alone is insufficient evidence of spatial
generalizability.

Finally, feature importance, coefficient direction, and predictive utility
should not be interpreted as causal evidence without a research design capable
of supporting causal identification.

\section{Limitations}

Several limitations should be considered when interpreting the results.

First, the analysis is based on annual province-level observations rather than
individual crashes or road segments. Aggregation reduces sample size and may
mask substantial within-province variation in road geometry, traffic behavior,
vehicle characteristics, enforcement, weather, and emergency response. The
resulting associations are therefore ecological and should not be interpreted
as individual-level effects.

Second, the cleaned analytical dataset contains 244 province-year observations,
while the forecasting dataset after lag construction contains 213 observations.
Although the panel covers 31 provinces over eight years, this remains a relatively
small sample for comparing flexible machine-learning algorithms. The nested temporal
benchmark contains only three outer forecasting years, which limits precision
in estimates of between-year performance variability.

Third, total traffic volume was used as the available exposure measure. A more
complete exposure metric such as vehicle-kilometers traveled, road-segment
traffic exposure, or population-adjusted mobility could improve both predictive
modeling and statistical inference.

Fourth, several relevant determinants of road fatalities were unavailable,
including detailed road geometry, infrastructure quality, seat-belt and helmet
use, enforcement intensity, emergency medical response time, socioeconomic
conditions, vehicle age, and province-level policy interventions. Their absence
may contribute to residual geographical heterogeneity and omitted-variable
confounding.

Fifth, reporting and measurement practices may differ across provinces and
years. Although the data underwent systematic quality-control checks, the
analysis cannot completely eliminate measurement error originating in the
underlying administrative sources.

Sixth, four province-year observations were excluded because of source-data
validity concerns. As a result, the panel is slightly unbalanced, including 30
observations in year 1400 and 28 observations in the final 1402 holdout.

Seventh, the spatial robustness analysis evaluates transfer to provinces absent
from training but does not model explicit spatial dependence or spillovers
between neighboring provinces. Future work could incorporate spatial
autoregressive structures, hierarchical models, geographical embeddings, or
graph-based approaches.

Eighth, cluster-robust standard errors are based on 31 province clusters.
Although this accounts for within-province dependence, finite-cluster
approximations may remain imperfect with a moderate number of clusters.
Furthermore, the Negative Binomial dispersion parameter was selected through
an AIC-based profile search and was subsequently treated as fixed in the final
clustered specification. Uncertainty associated with dispersion-parameter
selection is therefore not propagated into the reported standard errors.

Finally, the inferential component is observational. Province and year fixed
effects, exposure adjustment, clustered standard errors, jackknife analysis,
and estimator sensitivity improve robustness but do not provide causal
identification. The estimated coefficients should therefore be interpreted as
adjusted associations rather than causal effects.

\section{Conclusion}

This study developed a reproducible framework for provincial road traffic
fatality prediction in Iran that explicitly distinguishes temporal prediction,
spatial transferability, and retrospective statistical inference.

Using nested expanding-window validation and a locked final-year holdout,
Poisson regression achieved the strongest development-period temporal
performance, while Lasso regression achieved the best final-year holdout
performance with $R^2=0.955$, RMSE=59.94, and MAE=49.70.

The leave-one-province-out analysis showed that spatial transfer performance
varied substantially across models, with regularized linear models achieving the
strongest transfer performance in terms of RMSE. This emphasizes that temporal forecasting and
geographical generalization represent different evaluation objectives. Accordingly, forecasting performance should not be interpreted as evidence
of spatial transferability. Deployment to previously unseen provinces
requires additional validation or recalibration.

Retrospective Negative Binomial analysis substantially reduced the
overdispersion observed under the Poisson specification, with the Pearson
dispersion statistic decreasing from approximately 8.06 to 1.15. Nevertheless,
none of the examined policy-relevant variables demonstrated a robust
independent association with fatality counts at the conventional 5\%
significance level.
In particular, the analysis does not provide sufficient evidence to support
strong independent claims regarding speeding or a protective Class 2 vehicle
``pacing effect.''

The broader methodological conclusion is that high predictive accuracy,
geographical generalizability, and statistical evidence about individual risk
factors are distinct properties of a road-safety model. Evaluating each
explicitly provides a more defensible basis for both forecasting and policy
interpretation.

\bibliographystyle{plain}
\bibliography{references}

@article{lord2010crash,
  author  = {Lord, Dominique and Mannering, Fred},
  title   = {The Statistical Analysis of Crash-Frequency Data:
             A Review and Assessment of Methodological Alternatives},
  journal = {Transportation Research Part A: Policy and Practice},
  year    = {2010},
  volume  = {44},
  number  = {5},
  pages   = {291--305},
  doi     = {10.1016/j.tra.2010.02.001}
}

@article{mannering2020prediction,
  author  = {Mannering, Fred and Bhat, Chandra R. and Shankar, Venky
             and Abdel-Aty, Mohamed},
  title   = {Big Data, Traditional Data and the Tradeoffs between
             Prediction and Causality in Highway-Safety Analysis},
  journal = {Analytic Methods in Accident Research},
  year    = {2020},
  volume  = {25},
  pages   = {100113},
  doi     = {10.1016/j.amar.2020.100113}
}

@article{silva2020ml,
  author  = {Silva, Philippe Barbosa and Andrade, Michelle and Ferreira, Sara},
  title   = {Machine Learning Applied to Road Safety Modeling:
             A Systematic Literature Review},
  journal = {Journal of Traffic and Transportation Engineering
             (English Edition)},
  year    = {2020},
  volume  = {7},
  number  = {6},
  pages   = {775--790},
  doi     = {10.1016/j.jtte.2020.07.004}
}

@article{wen2022interpretability,
  author  = {Wen, Xiao and Xie, Yuanchang and Jiang, Liming
             and Li, Yan and Ge, Tingjian},
  title   = {On the Interpretability of Machine Learning Methods
             in Crash Frequency Modeling and Crash Modification
             Factor Development},
  journal = {Accident Analysis \& Prevention},
  year    = {2022},
  volume  = {168},
  pages   = {106617},
  doi     = {10.1016/j.aap.2022.106617}
}

@article{ali2024review,
  author  = {Ali, Yasir and Hussain, Fizza and Haque, Md Mazharul},
  title   = {Advances, Challenges, and Future Research Needs in
             Machine Learning-Based Crash Prediction Models:
             A Systematic Review},
  journal = {Accident Analysis \& Prevention},
  year    = {2024},
  volume  = {194},
  pages   = {107378},
  doi     = {10.1016/j.aap.2023.107378}
}

@article{bergmeir2018cv,
  author  = {Bergmeir, Christoph and Hyndman, Rob J. and Koo, Bonsoo},
  title   = {A Note on the Validity of Cross-Validation for Evaluating
             Autoregressive Time Series Prediction},
  journal = {Computational Statistics \& Data Analysis},
  year    = {2018},
  volume  = {120},
  pages   = {70--83},
  doi     = {10.1016/j.csda.2017.11.003}
}

@article{tafti2023iran,
  author  = {Sadeghian Tafti, Mohammad Reza and Ostovar, Afshin
             and Saeedi Moghaddam, Sahar and Shobeiri, Parnian
             and Ehrampoush, Mohammad Hassan and Salmani, Ibrahim
             and Khajeaminian, Mohammad Reza and Fallahzadeh, Hossein
             and Dehghani Tafti, Abbasali},
  title   = {Burden of Road Traffic Injuries in Iran:
             A National and Subnational Perspective, 1990--2019},
  journal = {Injury Prevention},
  year    = {2023},
  volume  = {29},
  number  = {2},
  pages   = {101--110},
  doi     = {10.1136/ip-2022-044677}
}

@article{jahanjoo2022iran,
  author  = {Jahanjoo, Fatemeh and Sadeghi-Bazargani, Homayoun
             and Asghari-Jafarabadi, Mohammad},
  title   = {Modeling Road Traffic Fatalities in Iran's Six Most
             Populous Provinces, 2015--2016},
  journal = {BMC Public Health},
  year    = {2022},
  volume  = {22},
  pages   = {2234},
  doi     = {10.1186/s12889-022-14678-5}
}

@techreport{who2024iranprofile,
  author      = {{World Health Organization}},
  title       = {Road Safety Iran (Islamic Republic of) 2023 Country Profile},
  institution = {World Health Organization},
  address     = {Geneva},
  year        = {2024}
}

\end{document}